\documentclass[11pt]{article}
\usepackage[T1]{fontenc}
\usepackage[margin=1in,top=0.86in,bottom=0.86in]{geometry}
\usepackage{amsmath,amssymb,amsthm}
\usepackage{booktabs}
\usepackage[numbers,sort&compress]{natbib}
\usepackage[hidelinks]{hyperref}
\newcommand{\E}{\mathbb{E}}
\newcommand{\Prb}{\mathbb{P}}
\newcommand{\ind}{\mathbf{1}}
\newcommand{\g}{\pi_h}
\newtheorem{proposition}{Proposition}

\title{A Counterexample to Conditional Utility Dominance\\
       under Marginal Policy Consistency}
\author{Ao Li \qquad Weitong Chen\\
        {\small Australian Institute for Machine Learning, Adelaide University, Adelaide, Australia}}
\date{}

\begin{document}
\maketitle

\begin{abstract}
Lemma~20 of \emph{Model Ensembling for Constrained Optimization}
(FORC 2025) asserts a bound on the conditional utility loss of a model-induced policy
relative to a comparator when the model is consistent on each policy's
action-coordinate level sets. We give a four-context counterexample with
two actions and exact consistency on every required level set.
The model-induced policy has higher expected utility overall but loses
\(3/10\) on a level set of the comparator, where the stated allowance
is \(0.004008\). The missing quantity is a residual moment on the
intersection of the conditioning event and an action bin. We prove a
replacement bound based on these intersection moments and specify a
sufficient condition for recovering the stated error allowance. The
unconditional utility comparison remains valid.
\end{abstract}

\section{The conditional claim}

Globus Harris et al.~\citep{globusharris2025} study problems in which a
predictor supplies the coefficients of a linear objective. Let \((X,Y)\)
have a fixed joint law, with \(Y\) in a set \(\mathcal Y\subset\mathbb R^d\)
such that \(\|y\|_\infty\le M\) for every \(y\in\mathcal Y\).
A model \(h\) maps contexts into \(\mathcal Y\). Policies take values in a
common feasible action set \(\Omega\subseteq[0,1]^d\).
The model-induced policy \(\g(x)\) maximizes \(a\cdot h(x)\) over
\(a\in\Omega\). We assume measurable policies and a measurable choice
of maximizer. Actual utility is \(a\cdot Y\).

Let \(\mathcal T\) partition \([0,1]\) into bins of width \(w\) and
write \(B_{q,j,\tau}=\{x:q_j(x)\in\tau\}\).
For \(r=Y-h(X)\), the paper's \(\alpha\)-consistency condition for a
policy \(q\) is
\begin{equation}
  \left\|\E\big[\ind_{\{X\in B_{q,j,\tau}\}}r\big]\right\|_\infty
  \le \alpha
  \qquad(j=1,\ldots,d,\ \tau\in\mathcal T).
  \label{eq:marginal}
\end{equation}
This is the mass-weighted form of Definitions~3--6 in
\citet{globusharris2025}. Empty bins contribute zero. In particular,
self-consistency means \eqref{eq:marginal} for \(q=\g\).

For an event \(C\) of positive probability, write
\(U(q\mid C)=\E[q(X)\cdot Y\mid X\in C]\).
Lemma~20 states that a self-consistent model consistent with every policy in
\(\mathcal P\) satisfies
\begin{equation}
 U(\g\mid C)\ \ge\ U(q\mid C)-
 \frac{2\alpha d}{\Prb(X\in B_{q,i,\tau})}-2wMd
 \label{eq:printed}
\end{equation}
for all \(q,q'\in\mathcal P\cup\{\g\}\) and all level sets \(C\) of
\(q'\). The printed denominator refers to \(q\)'s bin, while \(q'\)
defines \(C\). The statement gives no rule linking the two sets for
\(q'\ne q\). The proof takes \(C=B_{q,i,\tau}\), so its denominator
is \(\Prb(X\in C)\). The same distinction appears in Lemma~10 of
arXiv v1~\citep{globusharris2024}.

\section{An exactly consistent model with a conditional loss}

Take \(d=2\), \(\mathcal Y=[0,1]^2\), and
\(\Omega=\{e_1,e_2\}\), the two standard basis vectors. Let \(X\)
be uniform on \(\{0,1\}^2\) with deterministic labels given in
Table~\ref{tab:witness}. The comparator \(q(i,j)=e_{j+1}\) is itself
induced by the predictor \(x\mapsto q(x)\). Take \(\mathcal P=\{q\}\).

\begin{table}[ht]
\centering
\caption{The model policy selects by row and the comparator selects by column.
The model policy has a unique predicted maximizer at every context.}
\label{tab:witness}
\begin{tabular}{ccccc}
\toprule
\(x\) & \(h(x)\) & \(y(x)\) & \(\g(x)\) & \(q(x)\)\\
\midrule
\((0,0)\)& \((3/5,2/5)\)& \((1,0)\)& \(e_1\)& \(e_1\)\\
\((0,1)\)& \((3/5,2/5)\)& \((1/5,4/5)\)& \(e_1\)& \(e_2\)\\
\((1,0)\)& \((2/5,3/5)\)& \((0,1)\)& \(e_2\)& \(e_1\)\\
\((1,1)\)& \((2/5,3/5)\)& \((4/5,1/5)\)& \(e_2\)& \(e_2\)\\
\bottomrule
\end{tabular}
\end{table}

In table order, the first residual coordinate is
\((2,-2,-2,2)/5\). The second is its negative.
The nonempty bins for \(\g\) are rows and the nonempty bins for \(q\)
are columns. Each row and column has probability \(1/2\) and mean
residual zero in both coordinates. Thus \eqref{eq:marginal} holds
exactly for both policies. Set \(M=1\), \(\alpha=10^{-6}\), and
\(w=10^{-3}=\sqrt{\alpha/M}\), with the endpoints 0 and 1 in separate bins.

Let \(C=\{(0,1),(1,1)\}\). This is the comparator's level set
for its second coordinate in the bin containing 1. The model policy's
two utilities are \(1/5\) and \(1/5\), whereas the comparator's are
\(4/5\) and \(1/5\). Hence
\[
 U(\g\mid C)=1/5,\qquad U(q\mid C)=1/2,\qquad
 \frac{2\alpha d}{\Prb(X\in C)}+2wMd
     =\frac{501}{125000}<\frac{3}{10}.
\]
The loss also equals \(3/10\) on row \(0\), a level set of \(\g\).
All the relevant endpoint bins for either policy have mass \(1/2\).
Over the whole population, the actual and predicted utilities are
\(3/5\) for \(\g\) and \(1/2\) for \(q\). The counterexample persists
under arbitrarily fine partitions with \(w=1/m\) and \(\alpha=w^2\):
the level sets and the utility loss stay fixed as the printed allowance
tends to zero.

\paragraph{The invalid midpoint inequalities.}
In the proof on p.~14:17, let \(C=B_{q,i,\tau}\), \(m\) be the bin
midpoint, \(b=wMd/2\), and \(\E_C\) denote conditioning on \(X\in C\).
Write \(L_s(z)=\E_C[s(X)\cdot z]\), \(L_m(z)=m\,\E_C\sum_j z_j\),
and \(h=h(X)\) in these expressions. The proof uses four comparisons:
\[
\begin{aligned}
 \E_C\sum_j |m-\pi_{h,j}(X)|\,|Y_j| &\le b,
 & L_m(h)&\ge L_{\g}(h)-b,\\
 L_q(h)&\ge L_m(h)-b,
 & L_m(Y)&\ge L_q(Y)-b.
\end{aligned}
\]
These are the second, fourth, sixth and eighth inequalities of the
proof after cancelling common terms. Each uses one midpoint for several
coordinates, although the event fixes only \(|q_i(X)-m|\le w/2\).
On column~1, the first displayed inequality would require
\(0.7997\le 0.001\), and the third would require \(0.5\ge 0.9985\).
For the other two, take a single context with \(h=Y=(0,1)\) and
\(q=\g=e_2\). With \(C\) defined by \(q_1=0\) and the same partition,
both would require \(0.0005\ge 0.999\), despite zero residual.
The two comparisons between \(Y\) and \(h\) at the common midpoint
follow from consistency on the comparator's bin. On column~1 of
Table~\ref{tab:witness}, the action-weighted residual shifts the predicted gap
\(1/10\) by \(-2/5\), even though the mean residual is zero there.

\section{A bound using intersection moments}

For a policy \(s\), let \(m_\tau\) be the midpoint of bin \(\tau\)
and let \(p_C=\Prb(X\in C)>0\). Define
\[
 A_C(s)=\sum_{j=1}^d\sum_{\tau\in\mathcal T}
   m_\tau\,\big|\E[\ind_{\{X\in C\cap B_{s,j,\tau}\}}r_j]\big|.
\]
\begin{proposition}\label{prop:repair}
Under the bounded-label and common-action-set assumptions above, for
every policy \(q\) and measurable context set \(C\) with \(p_C>0\),
\begin{equation}
 U(\g\mid C)-U(q\mid C)
 \;\ge\;
 \E[(\g(X)-q(X))\cdot h(X)\mid X\in C]
 -\frac{A_C(\g)+A_C(q)}{p_C}-2wMd .
 \label{eq:replacement}
\end{equation}
\end{proposition}

\begin{proof}
For each coordinate \(j\) of \(s\), replace \(s_j(X)\) by the
midpoint of its own bin. Since \(|r_j|\le 2M\), the error in
\(\E[s_j(X)r_j\mid X\in C]\) is at most \(wM\). The bins partition
\(C\) for that coordinate. The absolute conditional expectation of
the midpoint approximation, summed across coordinates, is bounded
by \(A_C(s)/p_C\). Apply this estimate to \(s=\g\) and \(s=q\).
Expand \(Y=h(X)+r\), and use the pointwise optimality of \(\g\)
for the nonnegativity of the predicted gap.
\end{proof}

\paragraph{How tolerances combine.}
An aggregate bound of \(\alpha\) on the sum of absolute intersection
moments across bins for each \(s\in\{\g,q\}\) and \(j\) gives
\(A_C(s)\le d\alpha\), recovering \eqref{eq:printed}'s allowance with
denominator \(p_C\). A bound of \(\alpha\) per cell gives
\(A_C(s)\le\alpha\sum_j N_{s,j}(C)\), where \(N_{s,j}(C)\) counts
occupied bins in \(C\). For one policy coordinate taking \(K\) distinct
midpoints in \([1/2,1]\), let each cell have mass \(p_C/K\) and
residual \(-\alpha K/p_C\), realised by \(h=0\) and a signed label if
\(\alpha K/p_C\le M\). Each cell moment has magnitude \(\alpha\), and
the weighted conditional residual has magnitude at least \(K\alpha/(2p_C)\).

For finitely valued action coordinates, exact-value cells remove the
rounding term, so zero intersection moments give conditional utility
dominance. A lower bound on \(\E[(\g(X)-q(X))\cdot r\mid X\in C]\)
also controls the gap on any single event directly.

\paragraph{Unconditional comparison and scope.}
For \(C=\mathcal X\) the original bins give the single-policy error
\(d\alpha/w+wMd=2d\sqrt{\alpha M}\) at \(w=\sqrt{\alpha/M}\) with
\(1/w\) bins. Adding the two policies' errors gives the unconditional
allowance \(4d\sqrt{\alpha M}\) of Lemma~11. The white-box bounds in
\citet[Lemmas~17--19]{globusharris2025} use separate product-event
premises. \citet{du2025} use joint action-disagreement regions for
model reconciliation. \citet[Section~4]{noarov2025} use explicit
conditioning events for online conditional regret. Proposition~\ref{prop:repair}
concerns the population comparison given the stated moments.

\paragraph{Reproducibility and AI assistance.}
The Python ancillary file checks the finite examples with rational
arithmetic. OpenAI Codex assisted with drafting, source and proof checks,
and the checker. Google Gemini assisted with preparatory proof review.

\begingroup\small\raggedright
\bibliographystyle{plainnat}
\bibliography{references}

@inproceedings{globusharris2025,
  author    = {Globus Harris, Ira and Gupta, Varun and Kearns, Michael and Roth, Aaron},
  title     = {Model Ensembling for Constrained Optimization},
  booktitle = {6th Symposium on Foundations of Responsible Computing (FORC 2025)},
  series    = {Leibniz International Proceedings in Informatics},
  volume    = {329},
  pages     = {14:1--14:17},
  publisher = {Schloss Dagstuhl -- Leibniz-Zentrum f{\"u}r Informatik},
  year      = {2025},
  doi       = {10.4230/LIPIcs.FORC.2025.14}
}

@misc{globusharris2024,
  author = {Globus-Harris, Ira and Gupta, Varun and Kearns, Michael and Roth, Aaron},
  title  = {Model Ensembling for Constrained Optimization},
  year   = {2024},
  note   = {Preprint, arXiv:2405.16752v1},
  url    = {https://arxiv.org/abs/2405.16752v1}
}

@inproceedings{du2025,
  author    = {Du, Ally Yalei and Ngo, Dung Daniel and Wu, Zhiwei Steven},
  title     = {Reconciling Model Multiplicity for Downstream Decision Making},
  booktitle = {International Conference on Learning Representations},
  year      = {2025},
  url       = {https://proceedings.iclr.cc/paper_files/paper/2025/hash/948552777302d3abf92415b1d7e9de70-Abstract-Conference.html}
}

@inproceedings{noarov2025,
  author    = {Noarov, Georgy and Ramalingam, Ramya and Roth, Aaron and Xie, Stephan},
  title     = {High-Dimensional Prediction for Sequential Decision Making},
  booktitle = {Proceedings of the 42nd International Conference on Machine Learning},
  series    = {Proceedings of Machine Learning Research},
  volume    = {267},
  pages     = {46762--46783},
  year      = {2025},
  url       = {https://proceedings.mlr.press/v267/noarov25b.html}
}
\endgroup
\end{document}